\documentclass{article}

\usepackage{microtype}
\usepackage{graphicx}
\usepackage{subfigure}
\usepackage{booktabs}
\usepackage{hyperref}
\usepackage{comment}

\usepackage[accepted]{icml2025}
\makeatletter
\renewcommand{\ICML@appearing}{\textit{Accepted at the ICML 2026
Workshop on Decision-Making from Offline Datasets to Online
Adaptation: Black-Box Optimization to Reinforcement Learning.}}
\makeatother
\hypersetup{pdfsubject={ICML 2026 Workshop on Decision-Making from Offline Datasets to Online Adaptation: Black-Box Optimization to Reinforcement Learning}}

\usepackage{amsmath}
\usepackage{amssymb}
\usepackage{mathtools}
\usepackage[capitalize,noabbrev]{cleveref}

\usepackage{tikz}
\usepackage{pgfplots}
\pgfplotsset{compat=1.18}
\usepgfplotslibrary{groupplots}

\icmltitlerunning{Multimodal JEPA Pretraining for Sample-Efficient RL on Pokemon Red}

\begin{document}

\twocolumn[
\icmltitle{From Offline Trajectories to Online Adaptation: \\
           A Multimodal JEPA Pretraining Study on Pokemon Red}

\icmlsetsymbol{equal}{*}

\begin{icmlauthorlist}
\icmlauthor{Stefano Campese}{unitn}
\icmlauthor{Alessandro Moschitti}{agi}
\end{icmlauthorlist}

\icmlaffiliation{unitn}{University of Trento}
\icmlaffiliation{agi}{Amazon AGI}

\icmlcorrespondingauthor{Stefano Campese}{sircampydevelop@gmail.com}

\icmlkeywords{Self-supervised learning, JEPA, Reinforcement learning,
              Pokemon Red, Out-of-distribution generalization}

\vskip 0.3in
]

\printAffiliationsAndNotice{}

\begin{abstract}
We study self-supervised pretraining for reinforcement learning in a
long-horizon, partially-observable environment (Pokemon Red).
A multimodal JEPA encoder fusing pixels and game RAM is pretrained on
offline trajectories and used as a frozen feature extractor for downstream PPO.
On 48 held-out starting states never seen during training, frozen JEPA
outperforms generic vision pretraining (DINOv3), random initialization,
and full-encoder fine-tuning by 2--8$\times$ in cumulative reward.
Initializing JEPA from DINOv3 weights yields OOD performance
comparable in mean to end-to-end DreamerV3
($4.48 \pm 0.15$ vs $4.19 \pm 0.80$), with $\sim 5\times$ lower
cross-seed standard deviation, indicating substantially higher
reproducibility under a simpler two-stage pipeline.
Linear probes show fine-tuning catastrophically degrades the pretrained
representation: event-progression MSE rises $3.7\times$ while map and
party-HP probes lose 5--68\%.
A data ablation reveals that data \emph{diversity} matters more than data
\emph{expertise}: trajectories collected by a biased-random policy from
diverse starting states yield strictly better pretraining data than
trajectories from a trained expert policy on the same start distribution.
\end{abstract}

\section{Introduction}
\label{sec:intro}

Pokemon Red is a long-horizon, partially-observable game in which an
agent must navigate a 2D world, capture and train a party of creatures,
and progress through a scripted storyline by defeating eight gym
leaders and four Elite Four trainers. As an RL task it has three
properties that make it challenging: (i) episodes span tens of
thousands of frames, (ii) progress is gated by sparse, hand-coded
rewards (badges, story flags, level gains), and (iii) the same screen
can correspond to many different game states because critical
information (party HP, event flags, item bag) is hidden in the
emulator's RAM rather than visible on-screen. The community has
adopted Pokemon Red as a benchmark for sample-efficient RL with
sparse rewards \citep{PWhiddy2024PokemonRed, Suarez2024PufferLib}.
End-to-end RL on Pokemon Red is expensive and high-variance:
state-of-the-art world models like DreamerV3
\citep{Hafner2023DreamerV3} require tens of GPU-hours per seed and
exhibit large run-to-run variability. We ask whether the same task
can be solved more efficiently and more reproducibly by separating
representation learning from policy learning.
In this paper we study how offline trajectories collected in Pokemon
Red can be used to pretrain a representation that an online RL agent
later consumes. Concretely: we pretrain a multimodal JEPA encoder
\citep{Assran2023IJEPA, Bardes2024VJEPA, LeCun2022Path} that fuses
the screen pixels and a hand-engineered RAM feature vector on 5M
frames of offline data; we then run PPO \citep{Schulman2017PPO} on
top of this encoder for 5M environment steps; and we evaluate on 48
hand-crafted, human-validated starting states never seen during
training. We compare against end-to-end DreamerV3
\citep{Hafner2023DreamerV3} as a world-model reference, against raw
DINOv3 features \citep{Simeoni2025DINOv3} as a generic vision
pretraining reference, and against random-init and end-to-end
fine-tuned variants as ablations.

This setup sits in the broader space of offline-to-online learning,
where two complementary strategies are common.
The first is to fit a policy directly from offline data, e.g.\ via
behavioral cloning \citep{Pomerleau1991BC}, conservative value
regularization \citep{Kumar2020CQL}, in-sample expectile learning
\citep{Kostrikov2022IQL}, or return-conditioned sequence modeling
\citep{Chen2021DT}. The second, which we follow, is to use the
offline data only to learn a representation, and then to plug an
off-the-shelf online RL algorithm on top.
Adopting the second strategy lets us isolate three practical
questions that a practitioner faces independently of the policy class.
\textbf{(Q1)} What self-supervised objective transfers from offline
trajectories to online RL, and does multimodality (pixels + symbolic
state) help?
\textbf{(Q2)} How does the policy that collected the offline data
shape the resulting representation, holding the data budget fixed?
\textbf{(Q3)} Once the encoder is pretrained, should it be frozen
or fine-tuned during online adaptation?

\par\noindent\textbf{Findings.}
Each finding is supported by behavioral (downstream RL reward) and
mechanistic (linear probe) evidence.
\par\noindent\textbf{F1 (Q3). Freeze, do not fine-tune.}
Frozen multimodal JEPA dominates every other frozen-encoder choice
and end-to-end fine-tuned JEPA by 2--8$\times$ on OOD reward;
fine-tuning during PPO collapses performance below random init.
\par\noindent\textbf{F2 (Q1). Combine SSL paradigms.}
JEPA initialized from DINOv3 and pretrained on game trajectories
matches DreamerV3 in mean OOD reward ($4.48{\pm}0.15$ vs
$4.19{\pm}0.80$) with $\sim 5\times$ lower cross-seed standard deviation.
\par\noindent\textbf{F3 (Q3, mechanistic). Fine-tuning destroys structure.}
Linear probes show fine-tuning raises event-progression MSE
$3.7\times$ and loses 5--68\% on map and party-HP probes; the
downstream collapse mirrors a representational collapse and is
itself consistent across seeds ($\sigma{=}0.002$ on OOD reward),
i.e.\ structural rather than seed noise.
\par\noindent\textbf{F4 (Q2). Diversity beats expertise.}
Trajectories from a biased-random policy on diverse starts yield
strictly better pretraining data than trajectories from a trained
expert policy on the same starts; adding the expert data
\emph{degrades} the representation.

\par\noindent\textbf{Data.}
We release the 48-state OOD suite, and a
240-state curated benchmark (superset of the 48 states) on github\footnote{\url{https://github.com/sirCamp/jepa-pokemon-red}}.

\section{Related Work}
\label{sec:related}

\par\noindent\textbf{Offline-to-online RL.}
Offline policy learning fits a policy directly to the offline
dataset, e.g.\ via conservative value regularization
\citep{Kumar2020CQL}, in-sample expectile learning
\citep{Kostrikov2022IQL}, or return-conditioned sequence modeling
\citep{Chen2021DT}; offline-to-online finetuning then initializes
online RL from this policy. Our work is complementary: we use the
offline data only for \emph{representation} learning, leaving the
online algorithm (PPO) untouched. Findings F1 and F4 are therefore
composable with any of the methods above.

\par\noindent\textbf{Pretrained visual representations for control.}
The closest line of work to ours treats SSL pretraining as a frozen
perception module for downstream policy learning. \citet{Nair2022R3M}
introduced R3M, a frozen Ego4D representation for manipulation;
\citet{Majumdar2023VC1} introduced VC-1, a large-scale MAE-pretrained
``visual cortex'' for embodied AI, and report, consistently with
our F1, that frozen pretrained features outperform end-to-end
training across a range of embodied tasks. Both target visual control with natural-image pretraining;
our dual setting uses in-domain game trajectories with
pixels + RAM. %

\par\noindent\textbf{JEPA family.}
Joint-Embedding Predictive Architectures predict in latent space
rather than pixel space and have grown rapidly across modalities:
I-JEPA for static images \citep{Assran2023IJEPA}, V-JEPA for videos
\citep{Bardes2024VJEPA}, EB-JEPA as a unified energy-based library
\citep{Terver2026EBJEPA}, and LeWorldModel as a stable end-to-end JEPA
world model from raw pixels \citep{Maes2026LeWorldModel}. The
broader vision \citep{LeCun2022Path} motivates predictive
representations as a foundation for autonomous agents. 
EB-JEPA and LeWorldModel are the closest to ours: both study JEPA
as a representation for control on visual benchmarks. We extend
the line to a long-horizon, partially-observable game and add the
data axis (F4).

\par\noindent\textbf{Generalization in RL.}
Our OOD evaluation is a context-MDP study where the context is the
starting state \citep{Kirk2023Generalisation}; the ID/OOD gap we
observe (\cref{app:idvood}) is consistent with that survey's finding
that ID parity masks OOD degradation.

\par\noindent\textbf{Pokemon Red as an RL benchmark.}
Pokemon Red as an RL benchmark traces back to
\citet{PWhiddy2024PokemonRed} and the \texttt{pokemonred-puffer}
family \citep{Suarez2024PufferLib}; we use the \texttt{r2dreamer}
reimplementation of DreamerV3 \citep{Hafner2023DreamerV3} as the
end-to-end baseline, and DINOv2/v3 \citep{Oquab2023DINOv2,
Simeoni2025DINOv3} for the natural-image init variant.

\section{Method}
\label{sec:method}
Our pipeline has three stages: (i) collect 5M frames of offline
trajectories from 32 hand-crafted starting save-states using a
biased-random behavior policy; (ii) pretrain a multimodal JEPA
encoder on those frames; (iii) train PPO on top of the (frozen or
fine-tuned) encoder for 5M environment steps.
\par\noindent\textbf{Environment.}
All experiments are run inside the original Pokemon Red ROM,
emulated via PyBoy, a Python Game~Boy emulator. PyBoy exposes both
the raw framebuffer and the full 8\,kB main work RAM (WRAM) at every
step, which we use to construct multimodal observations (below). The
discrete action space has 7 elements (4-direction d-pad,
\textsc{a}, \textsc{b}, \textsc{start}); the \textsc{select} button
is masked out as it is unused in normal gameplay.

\par\noindent\textbf{Multimodal observations.}
We extract two modalities per step from PyBoy: the native Game~Boy
framebuffer $s_t \in \mathbb{R}^{144 \times 160 \times 3}$ (encoded
by a ViT with $16{\times}16$ patches), and a 423-dim symbolic vector
$r_t \in \mathbb{R}^{423}$ read from known WRAM addresses (processed
by a small MLP). $r_t$ is not raw bytes but a hand-engineered parse
of game-mechanic state: party, position, story flags, battle state.
The slice-by-slice composition is in \cref{tab:ram}.

We prefer this parsed feature vector to raw RAM bytes because it
is semantically dense (no unused address space), cheap (a few
hundred byte reads per step), and stable across all three regional
release revisions of the cartridge: the WRAM offsets we use
(\texttt{wBattleType}, \texttt{wPartyMons}, \texttt{wEventFlags},
etc.) are documented in the disassembled ROM \citep{pret_pokered}.

\par\noindent\textbf{Encoder fusion.}
The two streams are encoded independently and concatenated:
$z^{\text{vis}}_t = \mathrm{ViT}(s_t) \in \mathbb{R}^{384}$,
$z^{\text{ram}}_t = \mathrm{MLP}(r_t) \in \mathbb{R}^{128}$,
$z_t = W_{\text{fuse}} [z^{\text{vis}}_t \,;\, z^{\text{ram}}_t]
\in \mathbb{R}^{512}$,
where the RAM MLP is a 3-layer GELU network
$(423 \to 256 \to 256 \to 128)$ and $W_{\text{fuse}}$ is a single
linear projection. The fused $z_t$ is the latent on which the JEPA
pretraining losses (described next) operate. Neither modality is
sufficient alone: pixels miss off-screen RAM state (party HP,
event flags), and RAM misses dialog text and menu cues. Linear
probes (\cref{tab:probes}) confirm $z_t$ recovers all RAM-derived
targets near-perfectly while remaining usable as the sole input
to the downstream policy/value heads.
We also study a variant in which the visual ViT is initialized
from DINOv3-ViT-S \citep{Simeoni2025DINOv3} pretrained on natural
images (LVD-1689M).

\par\noindent\textbf{Pretraining objective.}
Following the JEPA family, the encoder is pretrained on offline
trajectories under a sum of three losses (no pixel reconstruction):
(i) an inverse-dynamics objective predicting the action from
$(z_t, z_{t+1})$;
(ii) a sigma-regularization term enforcing a non-collapsed embedding
distribution;
(iii) a latent-prediction loss training a small action-conditioned
predictor $g_\phi(z_t, a_t) \approx z_{t+1}$.
We use 5M frames of trajectory data drawn from 32 hand-crafted
starting save-states and a biased-random behavior policy (\emph{multistate}
data, used by default unless otherwise stated).

\par\noindent\textbf{Downstream RL.}
For each encoder variant we run PPO \citep{Schulman2017PPO} for 5M
environment steps, sampling starting states uniformly from the same
32 saves used for pretraining.
On top of the (frozen or fine-tuned) encoder we attach two
shallow MLP heads: a policy head $\pi(a \mid z) \,{=}\, \mathrm{softmax}(W_2\, \tanh(W_1 z))$
with $W_1 \in \mathbb{R}^{256 \times 512}$, $W_2 \in \mathbb{R}^{7 \times 256}$,
and an analogous value head with a scalar output.
The policy/value heads are always trained; only the encoder is
frozen or fine-tuned depending on configuration.
We compare four \emph{frozen-encoder} configurations
(JEPA-from-scratch, JEPA-with-DINOv3-init, raw frozen DINOv3, random
init) plus an \emph{end-to-end fine-tuned} JEPA variant.
As an end-to-end baseline we run DreamerV3 \citep{Hafner2023DreamerV3}
in the same env at the framework's default $64{\times}64$ resolution. The reward is the sum of 3 hand-coded shaping terms (event flags, gym badges, and tile exploration) read from the WRAM features; a precise breakdown is in
\cref{app:reward}.

\par\noindent\textbf{Evaluation states.}
We construct two evaluation sets, both as collections of starting save-states
from which a fresh PPO rollout is initiated.
\emph{In-distribution} (ID) is a set of 11 starting states drawn from
the same 32 saves used for both pretraining and PPO training; it
measures performance on the training distribution.
\emph{Out-of-distribution} (OOD) is a set of 48 starting states never
seen at any training stage, stratified across game progression
(pre-Brock, mid-game, late-game, Elite Four). Each OOD state is
reached by a human player via legitimate in-game progression and
inspected for absence of glitches, soft-locks, and illegal
party/item configurations which confound reward signals. %

\par\noindent\textbf{Experimental setup.}
We compare six conditions: four \emph{frozen-encoder} configurations
(JEPA-from-scratch, JEPA-with-DINOv3-init, raw frozen DINOv3,
random init), one \emph{end-to-end fine-tuned} JEPA, and \emph{DreamerV3}
trained end-to-end as a world-model reference (\cref{sec:method},
``Downstream RL''). %
Each condition runs three seeds (42, 43, 44). We roll out for
$T{=}2048$ steps per evaluation state (Pokemon Red has no terminal
state; one step = one button press + 24 emulator ticks) and average across seeds and states. We report (i) mean cumulative shaped
reward (\cref{app:reward}; higher reward = further story
progression in the same step budget) and (ii) unique
$(\texttt{map\_id},\texttt{x},\texttt{y})$ tiles visited
(\textsc{coords}, exploration coverage). Headline numbers use the
OOD set; ID is in \cref{app:idvood}.

\section{Results}
\label{sec:results}

\subsection{Frozen-encoder family comparison}
\label{sec:family}

\Cref{tab:family} reports OOD reward and exploration on the 48 OOD
states defined in \cref{sec:method} (a bar-chart visualization is in \cref{app:family-fig}).
Frozen JEPA dominates every other frozen-encoder choice by a large
margin on both metrics.
Notably, fine-tuning the pretrained JEPA encoder during PPO
\emph{collapses} OOD performance below the random-init baseline
($0.21$ vs $0.42$ reward); fine-tuning is not a free win.

\begin{table}[!ht]
\caption{OOD evaluation on 48 starting states, 3 seeds.
Reward is mean $\pm$ cross-seed std summed over $T{=}2048$ steps.
Coords is the number of unique
$(\texttt{map\_id},\texttt{x},\texttt{y})$ tiles visited per episode
(mean only); per-seed numbers in the appendix.}
\label{tab:family}
\setlength{\tabcolsep}{5pt}
\begin{small}
\begin{tabular}{lcc}
\toprule
Encoder & OOD reward & OOD coords \\
\midrule
JEPA frozen (DINO-init)        & $\mathbf{4.48 \pm 0.15}$ & 10.6 \\
JEPA frozen (scratch)          & $1.63 \pm 0.37$          & $\mathbf{23.7}$ \\
DINOv3 frozen                  & $0.81 \pm 0.36$          & 4.1  \\
Random init                    & $0.42 \pm 0.04$          & 5.7  \\
JEPA fine-tune (end-to-end)   & $0.21 \pm 0.00$          & 2.9  \\
\midrule
DreamerV3 (end-to-end WM)      & $4.19 \pm 0.80$          & 22.3 \\
\bottomrule
\end{tabular}
\end{small}
\end{table}

\subsection{DINO-init JEPA matches DreamerV3 on OOD}
\label{sec:dino}

The most striking comparison in \cref{tab:family} is
JEPA-with-DINOv3-init (frozen) against DreamerV3.
We frame this comparison primarily as a \emph{reproducibility}
result: JEPA's cross-seed standard deviation is
$\mathbf{\sim 5 \times}$ smaller than DreamerV3's
($0.15$ vs $0.80$), with all three JEPA seeds tightly clustered
in $[4.32, 4.61]$ versus DreamerV3's $[3.48, 5.06]$ (per-seed
numbers in the appendix).
With $n{=}3$, estimates of cross-seed variability remain uncertain.
Mean OOD reward is comparable in expectation
($4.48$ vs $4.19$, CIs overlap), and we report it as a
secondary observation rather than a parity claim, since
$n{=}3$ is too small to rule out a residual mean difference in
either direction.
Combined with $\sim 4\times$ cheaper downstream compute
(\cref{app:compute}), the simpler two-stage pipeline offers a more
reproducible and computationally cheaper route to performance
comparable in expectation to end-to-end world-model RL.

A trade-off is visible in coverage: DreamerV3 and frozen
JEPA-from-scratch explore $\sim 22{-}24$ unique tiles on average,
whereas DINO-init JEPA explores only $10.6$; it exploits more
reliably and explores less. We discuss this trade-off in
\cref{app:limits}.

\subsection{Fine-tuning destroys the representation}
\label{sec:probes}

The collapse of fine-tuned JEPA on OOD reward (\cref{tab:family}) is
mirrored at the representation level. We train linear probes on
features extracted by three encoders. The first is the original
JEPA pretraining checkpoint. The second is the encoder embedded
in the \emph{frozen} PPO agent (which should be bit-identical to
the first, as a sanity check). The third is the encoder embedded
in the \emph{fine-tuned} PPO agent. All three encoders are evaluated
on a held-out probe slice using accuracy for categorical targets
and MSE for regression targets (\cref{tab:probes}; \cref{fig:probes}
in the appendix shows the same data as preservation ratios).

\begin{table}[!ht]
\caption{Linear probe accuracy / MSE before and after PPO. Frozen
PPO leaves probe scores nearly unchanged (sanity check). Fine-tuned
PPO drives event-MSE up $3.7\times$ and map accuracy down 5.7 pp.}
\label{tab:probes}
\begin{small}
\begin{tabular}{lccc}
\toprule
Probe target            & JEPA    & Frozen PPO & FT PPO  \\
\midrule
map\_id (acc)           & 0.913   & 0.919      & $\mathbf{0.856}$ \\
battle\_state (acc)     & 0.996   & 0.996      & 0.990   \\
badge\_count (acc)      & 1.000   & 1.000      & 0.994   \\
event\_count (MSE $\downarrow$)  & 24.3    & 24.3       & $\mathbf{89.3}$ \\
party\_hp (MSE $\downarrow$)     & 0.041   & 0.041      & $\mathbf{0.069}$ \\
\bottomrule
\end{tabular}
\end{small}
\end{table}

The frozen-PPO encoder is bit-identical to the JEPA pretraining
checkpoint, and its probe scores remain nearly unchanged.
Fine-tuning reduces map accuracy by 5.7 percentage points,
increases party-HP MSE by $68\%$, and raises event-progression
MSE by a factor of $3.7$.
We interpret this as catastrophic interference between the dense
SSL gradient that shaped the encoder and the sparse, advantage-weighted
PPO gradient that overwrites it.
Notably, the downstream collapse is itself remarkably consistent across
seeds (cross-seed standard deviation of $0.002$ on OOD reward),
suggesting the failure is \emph{structural} rather than a high-variance
seed effect.
A caveat: probes capture the encoder, so we cannot fully rule out
that the policy/value heads contribute to the collapse;
partial-freeze ablations are left to follow-up work.

\subsection{Data diversity beats data expertise}
\label{sec:data}

We pretrain three additional JEPA encoders, varying only the
\emph{trajectory data source}, and evaluate them downstream
under the same frozen-PPO protocol (\cref{tab:data}).
Both data sources start from the same 32 save states; they differ only
in the policy used to roll out trajectories. The \emph{Multistate} source uses the biased-random policy of
\cref{sec:method}; the \emph{Puffer} source uses a publicly-released
PufferLib-trained policy rolled out from the same 32 saves
(see \cref{app:repro} for provenance).

\begin{table}[!ht]
\caption{Data ablation. JEPA pretrained on biased-random (multistate)
trajectories outperforms JEPA pretrained on expert (PufferLib-trained)
trajectories on the OOD set, even though both are 5M frames
from the same starting states.}
\label{tab:data}
\begin{small}
\begin{tabular}{lcc}
\toprule
JEPA pretraining data    & OOD reward & OOD coords \\
\midrule
Multistate-only (random) & $\mathbf{2.48}$ & $\mathbf{18.1}$ \\
Multistate $+$ Puffer    & 1.63           & 23.7   \\
Puffer-only (expert)     & 1.82           & 7.8    \\
\bottomrule
\end{tabular}
\end{small}
\end{table}

The mixed dataset yields the lowest OOD reward (1.63), followed by
expert-only (1.82) and multistate-only (2.48).
One possible explanation is the behavioral concentration of the
trained policy: from canonical starting states the expert policy
spends 50K frames visiting only $\sim 90$ unique tiles, never enters
combat, and concentrates 60--75\% of its actions on movement (vs
the much more uniform action distribution of the random behavior policy
that produced the multistate data; full numbers in
\cref{app:behavioral}).
We interpret this as a general pattern for SSL-for-RL: \emph{diverse}
state-action coverage drives representation quality; reward-optimal
trajectories are not a substitute.

We note that a confound applies to the \emph{Puffer-only} row: the
checkpoint we used to roll out trajectories carries no environment
configuration metadata, and we could not reproduce its expected
observation byte layout in any of five public PufferLib-family
codebases. Whether the degradation we observe is intrinsic to
expert-policy data or amplified by environment-format mismatch is
not fully separable from this evidence; we discuss this as a
methodological note in \cref{app:repro}.
A breakdown of the in-distribution vs out-of-distribution
generalization gap for each encoder is reported in
\cref{app:idvood}.

\section{Conclusion}

Multimodal \emph{frozen} JEPA encoders dominate every other
frozen-encoder choice and end-to-end fine-tuning on OOD starting
states by 2--8$\times$. %
Initializing JEPA from DINOv3 yields OOD reward comparable in mean
to end-to-end DreamerV3 with $\sim 5\times$ lower cross-seed standard deviation,
a reproducibility result under a substantially simpler two-stage
pipeline (frozen encoder + PPO).
Probe analysis explains the fine-tuning
failure mode, and a data ablation shows behavioral diversity beats
reward optimality for SSL pretraining data.
The practitioner takeaways are direct: freeze the encoder
downstream, combine natural-image SSL init with domain SSL,
prefer diverse over expert offline data, and version observation
dtype and env constants with any released RL checkpoint.
Limitations and follow-up directions are discussed in
\cref{app:limits}.

\section*{Impact Statement}
This paper studies self-supervised pretraining for reinforcement
learning on a single, well-studied benchmark (Pokemon Red); the
contribution is methodological and does not raise
application-specific ethical concerns. We highlight two practical
effects we anticipate as positive: first, the reduction in
downstream compute we report ($\sim 4\times$ relative to end-to-end
world-model RL, with the one-shot SSL pretraining cost amortized
across multiple downstream tasks) contributes to lowering the
energy footprint of long-horizon RL research; second, the
240-state human-validated benchmark we release improves
reproducibility in a sub-area where evaluation protocols are
currently ad hoc and cross-paper comparisons are difficult.
We also note one neutral but worth-stating point: as with most
offline-data-based methods, the quality and biases of the
offline dataset propagate into the learned representation (our
F4 result is a concrete instance of this), and practitioners
applying similar pipelines should audit the data-collection
policy as carefully as the architecture.

\bibliography{example_paper}
\bibliographystyle{icml2025}

\appendix
\onecolumn
\section{Composition of the RAM feature vector}
\label{app:ram}

\begin{table}[h]
\centering
\caption{Composition of the 423-dim RAM feature vector $r_t$.
``Slice'' is the chunk of the vector; ``Source addr'' is the WRAM
base from the disassembled ROM \citep{pret_pokered}; ``Norm.'' is
the normalization scheme applied before feeding the MLP. All
slices are concatenated in the order shown. The 8-dim badges
slice is the gym-badge bitmask read from a single WRAM byte; the
320-dim event-flag slice is the contiguous 40-byte event-progression
bitset (\texttt{0xD747} onwards), each bit encoding whether a
specific scripted event has been triggered (Oak's gift received,
Mt.~Moon fossil chosen, Snorlax woken, S.S.~Anne departed, etc.).}
\label{tab:ram}
\begin{small}
\begin{tabular}{lrll}
\toprule
Slice & Dim & Source addr & Norm. \\
\midrule
party.count                     & 1   & \texttt{wPartyCount}                & $/6$ \\
party.species (6 slots)         & 6   & \texttt{wPartyMons[i].species}      & $/190$ \\
party.hp\_ratio (6 slots)       & 6   & \texttt{wPartyMons[i].(cur,max)\_hp}& $\mathrm{cur}/\max$ \\
party.levels (6 slots)          & 6   & \texttt{wPartyMons[i].level}        & $/100$ \\
party.status (6 slots)          & 6   & \texttt{wPartyMons[i].status}       & bitfield $\to [0,1]$ \\
party.moves (6 slots $\times$ 4)& 24  & \texttt{wPartyMons[i].moves[k]}     & $/165$ \\
position.x, y                   & 2   & \texttt{wXCoord}, \texttt{wYCoord}  & $/255$ \\
position.map\_id                & 1   & \texttt{wCurMap}                    & $/247$ \\
position.direction              & 1   & \texttt{wPlayerDir}                 & code$/12$, codes $\in \{0,4,8,12\}$ \\
badges                          & 8   & \texttt{wObtainedBadges}            & per-bit $\{0,1\}$ \\
battle.in\_battle               & 1   & \texttt{wIsInBattle}                & $/2$ \\
money                           & 1   & \texttt{wPlayerMoney} (BCD)         & $/999{,}999$ \\
event\_flags                    & 320 & \texttt{wEventFlags} (40 bytes)     & per-bit $\{0,1\}$ \\
bag.item\_ids (20 slots)        & 20  & \texttt{wBagItems[i].id}            & $/255$ \\
bag.quantities (20 slots)       & 20  & \texttt{wBagItems[i].qty}           & $/99$ \\
\midrule
\textbf{total}                  & \textbf{423} & & \\
\bottomrule
\end{tabular}
\end{small}
\end{table}

\section{Per-seed numbers}

\begin{table}[h]
\centering
\caption{Held-out OOD reward per seed (3 seeds per row).
Per-seed values are rounded to two decimals for display; the
mean and cross-seed std reported in \cref{tab:family} are
computed from the unrounded values, which can lead to small
visual mismatches between tables (e.g.\ $\mathrm{mean}(0.20,
0.20, 0.21) = 0.21$ vs $0.20$ depending on the underlying
precision).}
\begin{tabular}{lccc}
\toprule
Encoder & seed 42 & seed 43 & seed 44 \\
\midrule
JEPA frozen (DINO-init)         & 4.50 & 4.32 & 4.61 \\
JEPA frozen (scratch)           & 1.61 & 2.00 & 1.27 \\
DINOv3 frozen                   & 0.91 & 0.41 & 1.12 \\
Random init                     & 0.47 & 0.40 & 0.39 \\
JEPA fine-tune                  & 0.20 & 0.20 & 0.21 \\
DreamerV3                       & 4.03 & 3.48 & 5.06 \\
\bottomrule
\end{tabular}
\end{table}

\section{Behavioral diagnostic from canonical states}
\label{app:behavioral}

From a single canonical starting state (\texttt{init.state}, the start
of the game) over 50{,}000 frames we record the action distribution and
exploration metrics of the biased-random behavior policy and the
PufferLib-trained policy:

\begin{table}[h]
\centering
\caption{Behavioral metrics from \texttt{init.state}, 50K frames.}
\begin{tabular}{lcc}
\toprule
Metric & Random & Puffer \\
\midrule
unique maps                  & 5     & 2  \\
unique (map, x, y)           & 324   & 91 \\
battle frames                & 61    & 0  \\
battle entries               & 1     & 0  \\
cumulative reward            & 53.91 & 4.82 \\
\midrule
left action share            & 15\%  & \textbf{63\%} \\
A-button share               & 25\%  & 6\% \\
start-button share           & 5\%   & \textbf{0\%} \\
\bottomrule
\end{tabular}
\end{table}

The same pattern (no battles, single-direction action concentration,
zero menu interaction) reproduces from a second canonical state
(\texttt{Bulbasaur.state}), ruling out state-dependent collapse and
suggesting an environment-format mismatch (see \cref{app:repro}).

\section{Methodological note: observation-format provenance for
released RL checkpoints}
\label{app:repro}

The \emph{Puffer-only} data source in \cref{sec:data} is collected by
rolling out a publicly-released PufferLib checkpoint
(\texttt{2spt2yun}, HuggingFace Hub) in our environment. Establishing
that the rollout is faithful to the policy's training distribution
turned out to be non-trivial, and we report the resulting protocol
because we believe it generalizes beyond this paper.

The checkpoint expects an observation of shape
$(128, 40, 4) = 20{,}480$ bytes. None of the five public
PufferLib-family codebases we surveyed (the
\texttt{pokemonred-puffer} fork, both v1 and v2 environments of
\citet{PWhiddy2024PokemonRed}, the wrapped variant via
\citet{Suarez2024PufferLib}, and two adjacent forks) exposes an
observation byte layout that matches this shape; the closest
reconstruction misses the target by 1{,}664 bytes. The released
checkpoint carries neither its training environment configuration
nor its byte-level observation dtype.

We therefore validate the rollout behaviorally rather than
byte-exactly. From two canonical starting states
(\texttt{init.state}, \texttt{Bulbasaur.state}) we observe that, in
our environment, the policy spends 50K frames visiting
$\sim 90$ unique tiles, never enters combat, and concentrates
60--75\% of its actions on a single direction
(\cref{app:behavioral}). This is not the behavior expected of a
trained Pokemon Red policy on a canonical start, and it is consistent
across both starts, ruling out a state-dependent failure and
strongly suggesting an environment-format mismatch.

\par\noindent\textbf{Implication for the data ablation.}
In \cref{tab:data}, OOD reward is highest for multistate-only
(2.48), followed by Puffer-only (1.82) and the mixture (1.63).
A possible observation-format mismatch affects both datasets that
include Puffer rollouts. We therefore cannot determine whether
this ordering would hold with the original observation format.

\par\noindent\textbf{Recommendation.}
For published RL checkpoints we recommend bundling: (i) the exact
observation dtype and byte layout, (ii) the environment configuration
hash or commit pin, and (iii) at least one canonical rollout sequence
(state, action, reward triples) sufficient to verify byte-level
reproducibility on a fresh install. Absent these, downstream reuse
is forced into behavioral validation, which is weaker and noisier.

\section{In-distribution vs out-of-distribution gap}
\label{app:idvood}

Comparing the in-distribution evaluation (11 training-matched states,
3 seeds) to the OOD set quantifies how each method generalizes from
training to unseen starts. Frozen JEPA-from-scratch achieves
$7.79 \pm 1.65$ ID and $1.63 \pm 0.37$ OOD ($4.78\times$ drop);
DreamerV3 achieves $8.58 \pm 2.32$ ID and $4.19 \pm 0.80$ OOD
($2.05\times$ drop). The ID parity is therefore masked by an OOD
generalization gap that the JEPA scratch encoder does \emph{not}
fully close. This observation motivates the DINO-init variant of
\cref{sec:dino}, whose full ID-OOD behavior we leave to follow-up
work since it requires per-method in-distribution re-evaluation.

\section{Limitations}
\label{app:limits}

\par\noindent\textbf{Single environment.}
All experiments are on Pokemon Red. Generality of the four findings
to other long-horizon RL environments is plausible but unverified
within this short paper.

\par\noindent\textbf{Resolution asymmetry vs DreamerV3.}
DreamerV3 is run at its standard $64{\times}64$ resolution; our JEPA
agents at the native $144{\times}160$ Game Boy resolution. We did not
re-train DreamerV3 at matched resolution. This asymmetry should, if
anything, favor JEPA via richer pixel input, so the mean-OOD parity
we report holds despite a handicap to the baseline running in the
opposite direction.

\par\noindent\textbf{Reward shaping.}
PPO is trained against the three-term shaped reward defined in
\cref{sec:method} (events, badges, tile exploration). The reward is
deliberately sparse on the badge term, at most one $+5.0$ pulse
per gym leader cleared, and dense on the exploration term but
very small ($+0.01$). DreamerV3 receives the identical scalar reward
but also fits a learned latent reward predictor that may exploit
pretrained features more effectively than the fixed shaped reward
does. Whether a richer reward signal (party HP, level progression,
catch counts) would close the OOD-reward gap for frozen JEPA is an
open question that we leave to future work.

\par\noindent\textbf{Three seeds.}
We report three seeds per condition. DINO-init JEPA (F2)
and fine-tuned JEPA (F3) show little variation in OOD reward
across these runs ($\sigma{=}0.15$ and $\sigma{=}0.002$,
respectively). More seeds are needed to estimate cross-seed
variability reliably.

\section{Probe quality as preservation ratio}
\label{app:probes-fig}

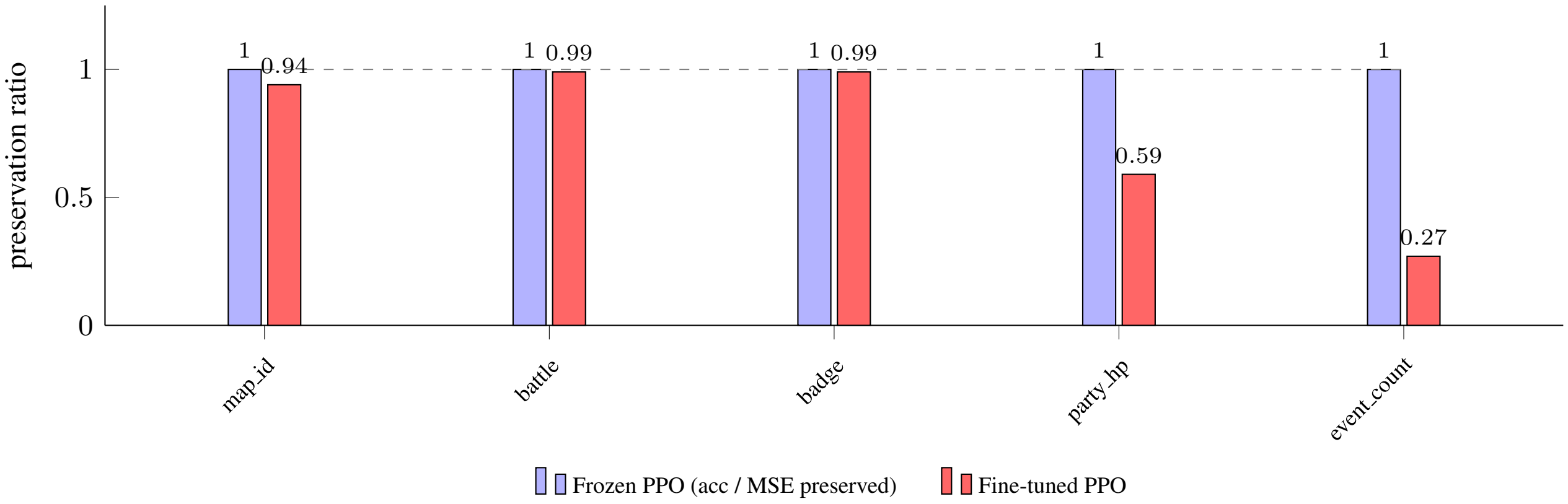
\begin{figure}[!ht]
\centering
\begin{tikzpicture}
\begin{axis}[
    width=\columnwidth, height=5.0cm,
    ybar, bar width=10pt,
    enlarge x limits=0.14,
    ymin=0, ymax=1.25,
    ylabel={preservation ratio},
    ylabel style={font=\footnotesize},
    yticklabel style={font=\footnotesize},
    xtick={1,2,3,4,5}, xticklabels={map\_id,battle,badge,party\_hp,event\_count},
    xticklabel style={font=\scriptsize, rotate=45, anchor=north east},
    nodes near coords,
    every node near coord/.append style={font=\scriptsize, color=black},
    axis lines*=left,
    tick style={black},
    clip=false,
    legend style={
        font=\scriptsize, draw=none, fill=none,
        at={(0.5,-0.42)}, anchor=north,
        legend columns=2, /tikz/every even column/.append style={column sep=0.4cm},
    },
]
\addplot[fill=blue!30, draw=black] coordinates {
    (1,      1.00)
    (2,        1.00)
    (3,         1.00)
    (4,     1.00)
    (5,  1.00)
};
\addplot[fill=red!60, draw=black] coordinates {
    (1,       0.94)
    (2,        0.99)
    (3,         0.99)
    (4,     0.59)
    (5,  0.27)
};
\legend{Frozen PPO (acc / MSE preserved), Fine-tuned PPO}
\draw[dashed, gray, thin] (axis cs:1,1) -- (axis cs:5,1);
\end{axis}
\end{tikzpicture}
\caption{Linear probe quality after PPO, expressed as a preservation
ratio relative to the JEPA pretraining checkpoint
($\mathrm{FT\,acc}/\mathrm{JEPA\,acc}$ for accuracy targets;
$\mathrm{JEPA\,MSE}/\mathrm{FT\,MSE}$ for regression targets).
A value of $1.0$ (dashed line) means perfect preservation. Frozen
PPO is identical by construction; fine-tuning degrades event-count
prediction to $27\%$ and party-HP to $59\%$ of the pretrained
encoder's quality.}
\label{fig:probes}
\end{figure}

The same probe data shown in \cref{tab:probes} is plotted in
\cref{fig:probes} below as a preservation ratio relative to the
JEPA pretraining checkpoint, making the per-target collapse of
fine-tuning visually immediate.

\section{Held-out OOD reward bar chart}
\label{app:family-fig}

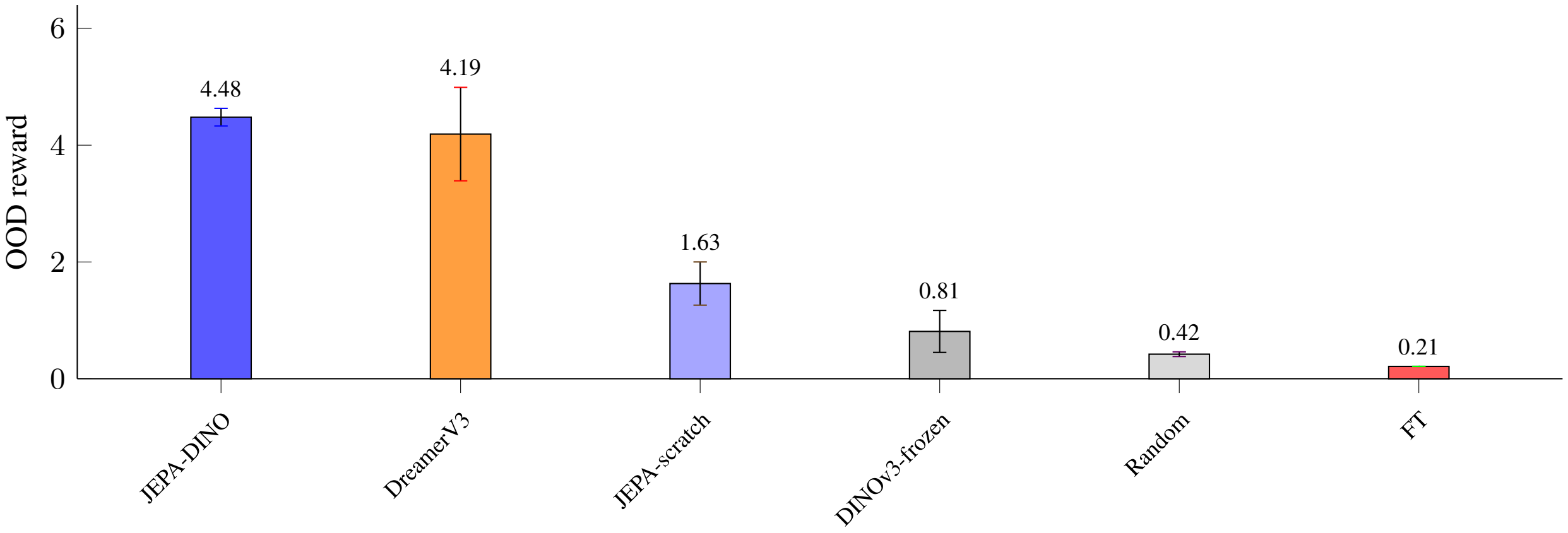
\begin{figure}[!ht]
\centering
\begin{tikzpicture}
\begin{axis}[
    width=\columnwidth, height=5.5cm,
    ybar, bar width=18pt,
    enlarge x limits=0.12,
    ymin=0, ymax=6.4,
    ylabel={OOD reward},
    ylabel style={font=\footnotesize},
    symbolic x coords={
        {JEPA-DINO}, {DreamerV3}, {JEPA-scratch},
        {DINOv3-frozen}, {Random}, {FT}
    },
    xtick={JEPA-DINO, DreamerV3, JEPA-scratch, DINOv3-frozen, Random, FT},
    xticklabel style={font=\scriptsize, rotate=45, anchor=north east},
    yticklabel style={font=\footnotesize},
    error bars/y dir=both, error bars/y explicit,
    axis lines*=left,
    tick style={black},
    clip=false,
]
\addplot+[bar shift=0pt, fill=blue!65, draw=black,
    error bars/.cd, y dir=both, y explicit]
    coordinates {({JEPA-DINO}, 4.48) +- (0, 0.15)};
\addplot+[bar shift=0pt, fill=orange!75, draw=black,
    error bars/.cd, y dir=both, y explicit]
    coordinates {({DreamerV3}, 4.19) +- (0, 0.80)};
\addplot+[bar shift=0pt, fill=blue!35, draw=black,
    error bars/.cd, y dir=both, y explicit]
    coordinates {({JEPA-scratch}, 1.63) +- (0, 0.37)};
\addplot+[bar shift=0pt, fill=gray!55, draw=black,
    error bars/.cd, y dir=both, y explicit]
    coordinates {({DINOv3-frozen}, 0.81) +- (0, 0.36)};
\addplot+[bar shift=0pt, fill=gray!30, draw=black,
    error bars/.cd, y dir=both, y explicit]
    coordinates {({Random}, 0.42) +- (0, 0.04)};
\addplot+[bar shift=0pt, fill=red!65, draw=black,
    error bars/.cd, y dir=both, y explicit]
    coordinates {({FT}, 0.21) +- (0, 0.00)};

\node[above, font=\scriptsize] at (axis cs:{JEPA-DINO},     4.63) {4.48};
\node[above, font=\scriptsize] at (axis cs:{DreamerV3},     4.99) {4.19};
\node[above, font=\scriptsize] at (axis cs:{JEPA-scratch},  2.00) {1.63};
\node[above, font=\scriptsize] at (axis cs:{DINOv3-frozen}, 1.17) {0.81};
\node[above, font=\scriptsize] at (axis cs:{Random},        0.46) {0.42};
\node[above, font=\scriptsize] at (axis cs:{FT},            0.21) {0.21};
\end{axis}
\end{tikzpicture}
\caption{Held-out OOD reward (mean $\pm$ cross-seed std, 3 seeds) by
encoder. JEPA-DINO seeds: $\{4.50, 4.32, 4.61\}$, range $0.29$;
DreamerV3 seeds: $\{4.03, 3.48, 5.06\}$, range $1.58$.
Frozen JEPA with DINOv3 initialization (\emph{JEPA-DINO})
matches end-to-end DreamerV3 in mean while being substantially more
reproducible. Fine-tuning the JEPA encoder during PPO (\emph{FT})
collapses below random initialization.}
\label{fig:family}
\end{figure}

\Cref{fig:family} below visualizes the OOD reward
reported in \cref{tab:family}, with cross-seed error bars and
per-seed values in the caption.

\section{Compute budget}
\label{app:compute}

JEPA pretraining takes $\sim 4$h on $8\times$ RTX 5090
($\sim 32$ GPU-h, one-shot and amortizable across downstream
tasks). PPO downstream takes $\sim 6$h on a single RTX 5090
(5M env steps); DreamerV3 takes $\sim 24$h on the same single
GPU for the same budget. Frozen-encoder PPO is therefore
$\sim 4\times$ cheaper at downstream time than end-to-end
DreamerV3, and the SSL pretraining cost is amortized after
$\sim 2$ downstream tasks.

\section{Reward shaping breakdown}
\label{app:reward}

We use a per-step shaped reward
$r_t = r_t^{\text{event}} + r_t^{\text{badge}} + r_t^{\text{coord}}$
summed from three terms, all derived from the WRAM features of
\cref{tab:ram}:
\begin{itemize}\setlength\itemsep{1pt}
\item \emph{event flags}: $r_t^{\text{event}} = 4.0 \cdot
  (\mathrm{events}_t - \mathrm{events}_{t-1})$, where
  $\mathrm{events}_t$ is the popcount of the 320-bit
  \texttt{wEventFlags} bitset. Each newly-set bit corresponds to a
  scripted progression event (item received, NPC dialog completed,
  cutscene cleared); the term is positive on every new bit and
  effectively zero in normal play once a region is exhausted.
\item \emph{gym badges}: $r_t^{\text{badge}} = 5.0 \cdot
  (\mathrm{badges}_t - \mathrm{badges}_{t-1})$, the popcount delta
  of \texttt{wObtainedBadges}. At most $+5.0$ per gym leader cleared.
\item \emph{tile exploration}: $r_t^{\text{coord}} = 0.01$ when the
  triple $(\texttt{wCurMap}, \texttt{wXCoord}, \texttt{wYCoord})$ is
  visited for the first time in the episode, $0$ otherwise.
\end{itemize}
The episode return is $R = \sum_{t=0}^{T} r_t$ with $T{=}2048$;
the ``OOD reward'' column of \cref{tab:family} is $R$ averaged
across the 48 OOD starting states and 3 random seeds. The same
shaped reward is consumed by both PPO and the DreamerV3 baseline.

\end{document}